%% file: main.tex
\documentclass{article}
\usepackage[T1]{fontenc}
\usepackage{iclr2027_conference,times}
\usepackage{amsmath,amssymb,graphicx,booktabs,subcaption,microtype}
\usepackage{color}
\usepackage{placeins}
\usepackage[hidelinks]{hyperref}
\newcommand{\KL}{\operatorname{KL}}
\newcommand{\E}{\mathbb E}
\newcommand{\paperimage}[2][]{\includegraphics[#1]{#2}}

\title{SDE Matching with Mixture Posteriors}
\newif\ifanonymous
\anonymousfalse
\author{%
  Odysseas Boufalis\thanks{Correspondence to: \texttt{ody.boufalis@gmail.com}} \\
  Informatics Institute \\
  University of Amsterdam \\
  \And
  Grigory Bartosh \\
  Informatics Institute \\
  University of Amsterdam \\
  \And
  Christian A. Naesseth \\
  Informatics Institute \\
  University of Amsterdam \\
}
\ifanonymous\else
  \iclrfinalcopy
\fi

\begin{document}
\maketitle
\ifanonymous\else
  \lhead{Preprint}
\fi
\input{sections/abstract}
\input{sections/introduction}
\input{sections/related-work}
\input{sections/background}
\input{sections/methods}
\input{sections/experiments}
\input{sections/conclusions}
\FloatBarrier
\bibliographystyle{iclr2027_conference}
\bibliography{references}

\clearpage
\appendix
\input{sections/derivations}
\input{sections/experimental-details}
\end{document}

%% file: sections/abstract.tex
\begin{abstract}
SDE Matching trains latent stochastic differential equations using samples
from the posterior marginals, avoiding expensive simulation of posterior trajectories.
A single Gaussian at each time can be restrictive when the observations
admit several latent explanations or leave open how the state evolves
between sparse measurements. We extend SDE Matching to Gaussian mixtures and retain simulation-free training by averaging the component
drifts using their responsibilities at the current state. Experiments with
ambiguous observations and branching dynamics illustrate the benefits of mixtures.
On M\"uller--Brown, where observing only the endpoints leaves the transition
time uncertain, the mixture achieves a lower mean test objective than a
full-covariance Gaussian. We also observe gains on this objective in
experiments that jointly learn the prior and posterior on stochastic Lorenz
and Porto taxi. The effect on generated observation marginals varies across
settings.
\end{abstract}

%% file: sections/introduction.tex
\section{Introduction}\label{sec:introduction}

Many stochastic systems evolve continuously, but their state is observed only
at discrete times and often with noise. Latent stochastic differential
equations (SDEs) describe the dynamics between measurements through a learned
drift and diffusion. Fitting these models requires inferring a distribution
over latent trajectories that could have produced the observations.

One way to fit a latent SDE is to simulate trajectories from a variational
posterior and differentiate through the solver
\citep{li2020scalablegradientsstochasticdifferential}. SDE Matching
\citep{bartosh2025sdematchingscalablesimulationfree} parameterizes the posterior
marginals directly. Training then uses samples at individual times, avoiding
repeated simulation of posterior trajectories.

While SDE Matching in principle accommodates normalizing flow-based marginals, the original experiments use unimodal Gaussian posterior
marginals. A single Gaussian can be restrictive when the posterior marginals
are skewed or have several modes. A more flexible variational family can
approximate the true posterior more closely
and yield a tighter evidence lower bound. We investigate the benefits of
Gaussian mixture marginals while retaining simulation free training.

\subsection{Contributions}

\begin{enumerate}
  \renewcommand{\labelenumi}{(\roman{enumi})}
  \setlength{\itemsep}{0pt}
  \item \textbf{Mixture marginals for SDE Matching.} We construct a posterior
  SDE for Gaussian mixture marginals with uniform weights. Its drift averages
  the component drifts using their responsibilities at the current state.
  The full path training objective can be estimated from marginal samples.
  \item \textbf{Evaluation across observation settings.} We illustrate the
  role of mixtures in sign ambiguity and unobserved branching. We compare
  mixtures with a Gaussian with full covariance on M\"uller--Brown and
  evaluate the test objective on stochastic Lorenz and Porto taxi trajectories
  when the prior is learned with the posterior.
\end{enumerate}

%% file: sections/related-work.tex
\section{Related Work}\label{sec:related-work}

\paragraph{Variational inference for diffusions.}
\citet{archambeau2007gaussian} approximated the posterior over diffusion
paths with a Gaussian process, whose moments can be computed by solving
ordinary differential equations. To learn the dynamics,
\citet{archambeau2007variational} used the same approximation and its variational bound
to estimate the drift parameters and process noise covariance. With a neural
posterior drift, \citet{li2020scalablegradientsstochasticdifferential}
estimated the bound using simulated paths and differentiated the objective using a numerically integrated stochastic adjoint. SDE Matching estimates the objective from
posterior marginal samples, avoiding posterior simulation during training
\citep{bartosh2025sdematchingscalablesimulationfree,course2023amortized,bartosh2024neuralflow}.

\paragraph{Mixture approximations.}
Combining simple distributions into a mixture is a way to make a variational
posterior more flexible
\citep{jaakkolamixture99,gershman2012nonparametricvariationalinference}.
To use this idea for posterior marginals in a latent SDE, we need a drift
that produces those marginals over time. For components with a shared
diffusion coefficient, work on diffusion bridge mixtures and transition path
sampling obtains such a drift by averaging the component drifts with their
responsibilities at the current state
\citep{peluchetti2023diffusionbridgemixturetransports,du2024doobslagrangiansampleefficientvariational}.

\paragraph{Drifts for prescribed marginals.}
\citet{brigo2000prescribedmarginals,brigo2002mixturediffusion} constructed
diffusions with prescribed time marginals, including mixtures of densities.
\citet{sutter2016variationalpath} used this idea for variational inference,
deriving a drift for Gaussian mixture marginals and fitting the posterior by
solving an optimal control problem using numerical integration. We use Gaussian mixture marginals within
SDE Matching, where an encoder conditions the posterior on observations and
the training objective is unbiasedly estimated from direct marginal samples.

Once the posterior marginals are specified, several drifts can produce them. Two concurrent works, Helmholtz-SDE \citep{smith2026closingapproximationgapsimulationfree} and Gauge Matching \citep{bartosh2026gaussianflowdynamics} propose to explore this freedom.
Helmholtz-SDE computes a marginal-preserving correction to the posterior
drift from its mismatch with the prior drift. Gauge Matching learns such a
correction directly through the variational objective. The practical Helmholtz-SDE
algorithm is restricted to Gaussian marginals and state-independent diffusion, whereas Gauge Matching also supports state-dependent diffusion.

%% file: sections/background.tex
\section{Background}\label{sec:background}
Neural stochastic differential equations (SDEs) model stochastic dynamics in continuous time from sparse, noisy measurements. In a latent SDE model, the SDE governs the hidden state, and a probabilistic observation model links it to measurements at the observation times.

Let $X=\{(x_{t_i},t_i)\}_{i=1}^N$, with $0\leq t_1<\cdots<t_N\leq T$. The generative model defines a prior path law $P_\theta$ over $Z=(z_t)_{0\leq t\leq T}$ and a factorized observation likelihood,
\begin{gather}
 dz_t = h_\theta(z_t,t)\,dt + g_\theta(z_t,t)\,dW_t,
 \qquad z_0 \sim p_\theta(z_0), \label{eq:prior}\\
 p_\theta(X\mid Z) = \prod_{i=1}^N p_\theta(x_{t_i}\mid z_{t_i}).
 \nonumber
\end{gather}
To infer latent paths given $X$, we use a variational posterior SDE with path law $Q=Q_{\theta,\varphi}(\cdot\mid X)$. Its drift and initial distribution depend on $X$, and it shares the diffusion coefficient $g_\theta$ with the prior.
\begin{equation}\label{eq:posterior}
 dz_t=f_{\theta,\varphi}(z_t,t;X)\,dt+g_\theta(z_t,t)\,dW_t,
 \qquad z_0\sim q_{\varphi,0}(z_0\mid X).
\end{equation}

We use an evidence lower bound (ELBO) on path space
\citep{archambeau2007gaussian,archambeau2007variational,li2020scalablegradientsstochasticdifferential}
to optimize the generative
parameters $\theta$ and variational parameters $\varphi$ jointly. With a
fixed prior and observation model, we optimize only the variational
parameters. For a sequence $X$, the negative ELBO is
\begin{equation}\label{eq:pathobjective}
 \mathcal L(\theta,\varphi;X)
 =-\E_{Z\sim Q_{\theta,\varphi}(\cdot\mid X)}\log p_\theta(X\mid Z)
 +\KL\bigl(Q_{\theta,\varphi}(\cdot\mid X)\|P_\theta(\cdot)\bigr).
\end{equation}
The KL in Equation~\eqref{eq:pathobjective} compares the variational path
law given $X$ with the prior path law $P_\theta$. The model's exact
posterior over paths is given by Bayes' rule,
\[
 P_\theta(\mathrm d Z\mid X)
 =\frac{p_\theta(X\mid Z)P_\theta(\mathrm d Z)}{p_\theta(X)},
 \qquad
 p_\theta(X)=\int p_\theta(X\mid Z)P_\theta(\mathrm d Z).
\]
The KL to this exact posterior is the gap between the log evidence and
the ELBO. In terms of the negative ELBO,
\[
 \mathcal L(\theta,\varphi;X)
 =-\log p_\theta(X)
  +\KL\bigl(Q_{\theta,\varphi}(\cdot\mid X)\|P_\theta(\cdot\mid X)\bigr)
 \geq -\log p_\theta(X).
\]
We write $\mathcal L(Q)$ for Equation~\eqref{eq:pathobjective} when $\theta$, $\varphi$
and $X$ are clear from context. In its KL to the prior, the chain rule
separates the initial state KL from the divergence between the path laws
conditional on $z_0$. Under the change of measure conditions of
Girsanov's theorem, with a shared invertible diffusion coefficient, the latter term
becomes the integrated squared drift mismatch. This gives the standard
three term form used in latent SDEs and SDE Matching
\citep{li2020scalablegradientsstochasticdifferential,bartosh2025sdematchingscalablesimulationfree},
\begin{align}
\mathcal L(Q)
&= \mathcal L_{\mathrm{rec}}(Q)
 + \KL\bigl(q_{\varphi,0}(\cdot\mid X)\|p_\theta(\cdot)\bigr)
\nonumber\\
&\quad + \frac12\int_0^T
\E_{q_{\varphi,t}}\|u(z,t;X)\|^2\,dt,
\label{eq:baseobjective}
\end{align}
where $u=g_\theta^{-1}(h_\theta-f_{\theta,\varphi})$ and $q_{\varphi,t}$ is the marginal density of $Q$ at time $t$. The second term is the KL between the initial posterior given $X$ and the initial prior, also called the prior loss. The integral is the dynamics loss. The reconstruction loss is the expected negative log likelihood at the observation times,
\begin{equation}
\mathcal L_{\mathrm{rec}}(Q)
= -\sum_{i=1}^N
\E_{q_{\varphi,t_i}}
\log p_\theta(x_{t_i}\mid z_{t_i}).
\end{equation}
SDE Matching parameterizes the marginals through $z_t=F_\varphi(\epsilon,t,X)$, with $\epsilon\sim\mathcal N(0,I)$. Differentiating $F_\varphi$ in time defines a transport velocity. Combining that velocity with corrections for the marginal score and the divergence of the diffusion covariance gives a compatible posterior drift. This construction lets us estimate the training objective from marginal samples without integrating the posterior SDE. Appendix~\ref{app:construction} gives the details. To generate new trajectories after training, we simulate the prior and apply the observation model.

An affine choice of $F_\varphi$ with Gaussian base noise gives a Gaussian at each
time. This family can represent correlated uncertainty with a full covariance
matrix, but its density has only one mode. A many-to-one observation map can
leave distinct latent states compatible with the same observations. This
motivates changing the family of marginals while retaining direct sampling.

%% file: sections/methods.tex
\section{Methods}\label{sec:method}
We extend Gaussian SDE Matching to Gaussian mixture posterior marginals with non-linear drifts. Direct access to the marginals lets us estimate the training objective from marginal samples without simulating posterior trajectories.

\subsection{Gaussian Mixture Posterior Marginals}\label{sec:mixture}

For each observed sequence, we parameterize the posterior marginal as
\begin{equation}\label{eq:mixture}
 q_t(z_t\mid X)=\frac1K\sum_{k=1}^K q_{k,t}(z_t\mid X),\qquad
 q_{k,t}=\mathcal N\bigl(\mu_k(t,X),\Sigma_k(t,X)\bigr),
 \quad \Sigma_k=S_kS_k^\top.
\end{equation}
Each invertible scale $S_k$ determines a component
sample $z_t^{(k)}=\mu_k+S_k\epsilon$.
The corresponding transport velocity is
\begin{equation}\label{eq:componentquantities}
v_k(z,t;X)
=\dot\mu_k+\dot S_k S_k^{-1}(z-\mu_k).
\end{equation}
Dots denote time derivatives with $X$ held fixed.
Each Gaussian component has score
\[
\nabla_z\log q_{k,t}(z\mid X)=-\Sigma_k^{-1}(z-\mu_k).
\]
Writing $a_\theta=g_\theta g_\theta^\top$,
the construction in Appendix~\ref{app:construction} gives the component drift
\begin{equation}\label{eq:postdrift}
f_k
=v_k+\tfrac12a_\theta\nabla_z\log q_{k,t}(z\mid X)
+\tfrac12\nabla_z\cdot a_\theta.
\end{equation}
We combine these drifts using the component responsibilities:
\begin{equation}\label{eq:marginaldrift}
 \bar f(z,t;X)=\sum_{k=1}^K\gamma_k(z,t;X)f_k(z,t;X),
 \qquad \gamma_k(z,t;X)=\frac{q_{k,t}(z\mid X)}{\sum_jq_{j,t}(z\mid X)}.
\end{equation}
Because all components share the diffusion, summing their Fokker--Planck equations shows that $q_t$ evolves under $\bar f$. Assuming the SDE is well posed, the SDE with drift $\bar f$, diffusion $g_\theta$, and initial density $q_0$ therefore has the prescribed mixture marginals.

Its path law, denoted $\bar Q$, generally differs from $K^{-1}\sum_k Q_k$, the law obtained by sampling one component index and retaining it for an entire path. Although these constructions share the same one-time marginals, they need not share temporal correlations or path-space KL divergences. In $\bar Q$, the drift combines components using responsibilities that depend on the current state and time and so there is no persistent component label in its SDE state. Component mean curves describe the parameterized marginals, not sample paths of $\bar Q$.

\subsection{Training Objective}\label{sec:marginal}
The reconstruction term of $\mathcal L(\bar Q)$ depends on the mixture
marginals, and the dynamics term also depends on $\bar f$. We replace the
initial mixture KL with the average component KL, a closed form upper bound
for a Gaussian prior. This avoids Monte Carlo noise in the initial term at
the cost of a potentially looser bound. The resulting objective is
\begin{align}\label{eq:mixtureobjective}
 \widetilde{\mathcal L}_{\mathrm{mix}}
 &= -\sum_i\E_{q_{t_i}}\log p_\theta(x_{t_i}\mid z_{t_i})
 +\frac1K\sum_k\KL(q_{k,0}(z_0)\|p_\theta(z_0))\\
 &\quad+\frac12\int_0^T\E_{q_t}
 \left\|g_\theta^{-1}(h_\theta-\bar f)(z_t,t;X)\right\|^2\,dt.\nonumber
\end{align}
By convexity of KL,
\begin{equation}\label{eq:boundorder}
 -\log p_\theta(X)\leq\mathcal L(\bar Q)\leq\widetilde{\mathcal L}_{\mathrm{mix}}.
\end{equation}
For each fixed observation sequence $X=x$, the gap between $\widetilde{\mathcal L}_{\mathrm{mix}}$ and $\mathcal L(\bar Q)$ equals the mutual information $I_q(C;Z_0\mid X=x)$ and is between zero and $\log K$. The gap measures how informative the initial state is about the component identity. It vanishes when initial component distributions coincide, even if they separate later. Appendix~\ref{app:initial-kl} derives this identity.

To estimate the dynamics integral we use the reparameterization trick and Monte Carlo, sample $t\sim\mathcal U[0,T]$, $c\sim\mathcal U\{1,\ldots,K\}$, and $\epsilon\sim\mathcal N(0,I)$, set $z=\mu_c+S_c\epsilon$, and evaluate
\begin{equation}\label{eq:driftestimator}
 \widehat{\mathcal L}_{\mathrm{dyn}}
 =\frac T2\left\|g_\theta(z,t)^{-1}\bigl[h_\theta(z,t)-\bar f(z,t;X)\bigr]\right\|^2.
\end{equation}
Reconstruction uses marginal samples at observation times. Uniformly
subsampling one observation requires multiplying its contribution by $N$.
Neither estimator requires simulation of posterior trajectories.

Algorithm~\ref{alg:mixture-training} summarizes training with one latent draw
per dynamics time. This estimator evaluates all $K$ component densities and
drifts at the sampled state. The component probabilities are fixed at $1/K$,
so gradients can be computed by backpropagating through the reparameterized
latent sample and the loss conditional on the sampled index. With learned
probabilities, the gradient must also account for how the distribution of
the index changes, for example by using REINFORCE or summing explicitly
over the component indices.

The implementation draws one state from each component at the same time $t$
and averages the $K$ dynamics costs. This also estimates the
mixture expectation and requires $K^2$ component density and drift evaluations
per sampled time. At $K=1$, the construction recovers Gaussian SDE Matching as a
special case.

\newcounter{trainingalgorithm}
\medskip
\noindent
\begin{minipage}{\linewidth}
\refstepcounter{trainingalgorithm}\label{alg:mixture-training}
\hrule\vspace{3pt}
\noindent\textbf{Algorithm \thetrainingalgorithm}\quad Mixture SDE Matching training
\par\vspace{3pt}\hrule\vspace{4pt}
\noindent\textbf{Require:} Training sequences $X$, prior and observation parameters
$\theta$, posterior parameters $\varphi$, and mixture size $K$.
\begin{enumerate}
  \renewcommand{\labelenumi}{\arabic{enumi}:}
  \setlength{\itemsep}{0pt}
  \setlength{\parsep}{0pt}
  \setlength{\topsep}{3pt}
  \item \textbf{While} training continues \textbf{do}
  \item \quad Draw a minibatch and encode each sequence $X$.
  \item \quad For each sequence, draw $t\sim\mathcal U[0,T]$,
  $c\sim\mathcal U\{1,\ldots,K\}$, and $\epsilon\sim\mathcal N(0,I)$.
  \item \quad Sample $z\gets\mu_c(t,X)+S_c(t,X)\epsilon$.
  \item \quad Evaluate the $K$ component densities and drifts at $z$.
  Compute $\bar f$ by Equation~\eqref{eq:marginaldrift}.
  \item \quad Compute $\widehat{\mathcal L}_{\mathrm{dyn}}$ by
  Equation~\eqref{eq:driftestimator}.
  \par\noindent\quad\textit{Option:} At the same $t$, draw one state from each
  component, evaluate all $K$ drifts and densities at each state, and average
  the $K$ costs. This removes noise from sampling the component index.
  \item \quad Draw an observation index $i$ uniformly and sample
  $z_{t_i}\sim q_{t_i}$. Use $-N\log p_\theta(x_{t_i}\mid z_{t_i})$ for reconstruction.
  \item \quad Compute the average component KL at time zero.
  \item \quad Average the total loss over the minibatch and update the
  trainable parameters.
  \item \textbf{end while}
\end{enumerate}
\vspace{2pt}\hrule
\end{minipage}
\par

%% file: sections/experiments.tex
\section{Experiments}\label{sec:exp}
Two controlled experiments illustrate what Gaussian mixture posterior marginals can represent. We compare a diagonal Gaussian ($K=1$) with uniformly weighted mixtures of diagonal Gaussians. M\"uller--Brown uses a fixed prior and adds a Gaussian baseline with full covariance. On stochastic Lorenz and Porto taxi trajectories, we learn the prior and posterior jointly. The mixtures in the quantitative experiments are trained with the objective in Equation~\eqref{eq:mixtureobjective}. Appendix~\ref{app:protocols} gives the model and optimization settings.

\subsection{Alternative latent explanations}
\begin{figure}[!htb]\centering
\begin{subfigure}{.48\linewidth}\paperimage[width=\linewidth,trim=14bp 15bp 0bp 0bp,clip]{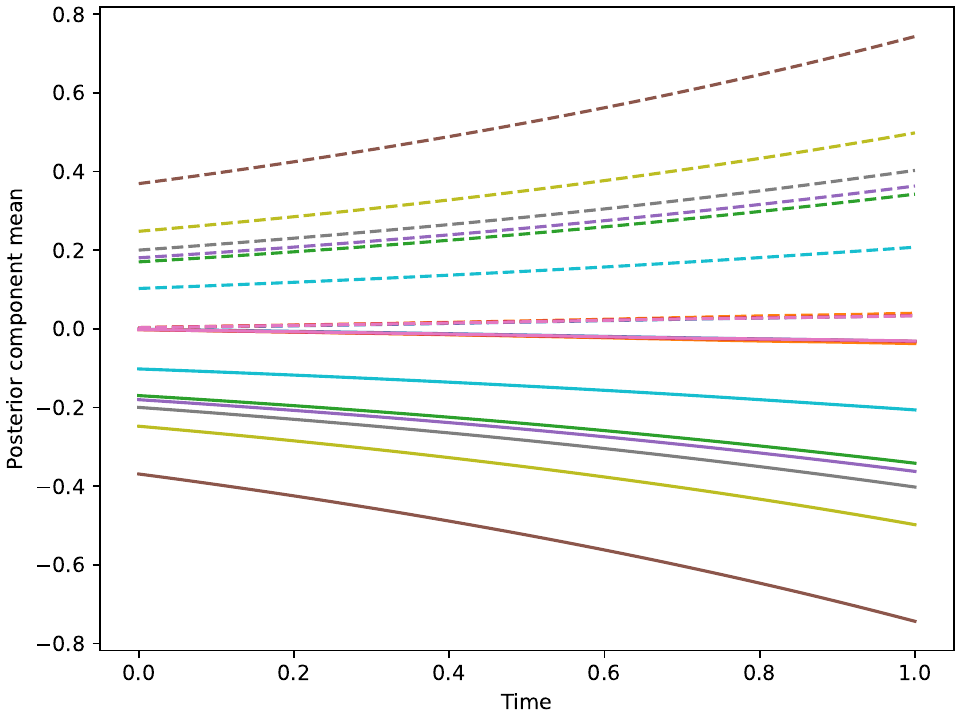}\caption{Mixture posterior}\end{subfigure}\hfill
\begin{subfigure}{.48\linewidth}\paperimage[width=\linewidth,trim=14bp 15bp 0bp 0bp,clip]{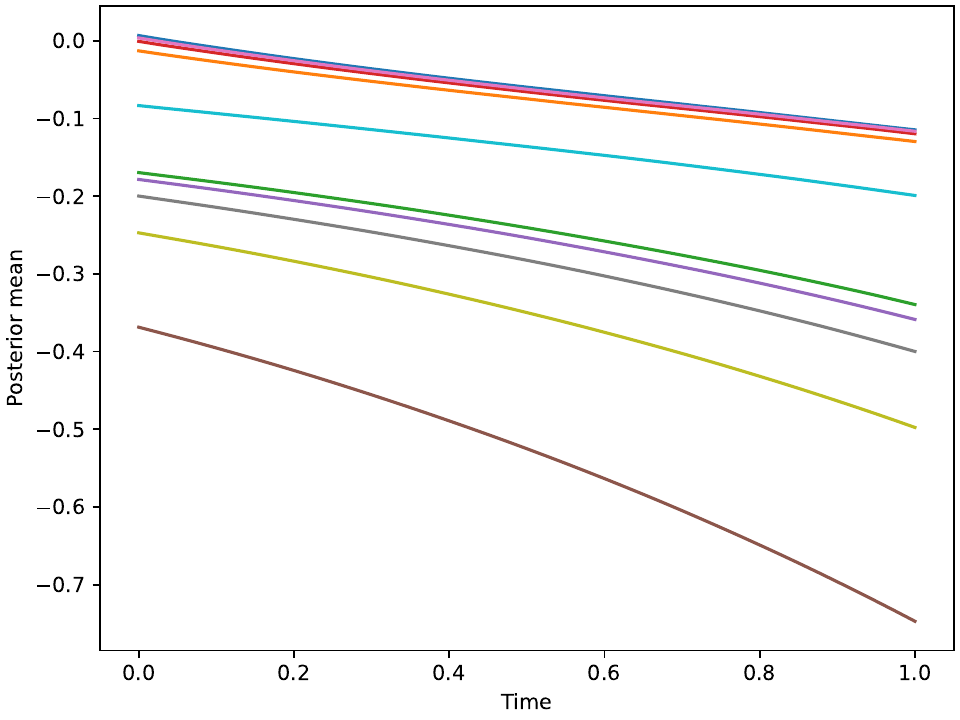}\caption{Gaussian posterior}\end{subfigure}
\caption{Sign-ambiguous observations. Component means of the $K=2$ posterior represent opposite signs under a fixed squared observation map. Both panels show posterior marginal means against time for the same held-out examples from runs with seed 42. The mixture uses marginal drift.}\label{fig:squared}
\end{figure}

\paragraph{Sign-ambiguous observations.}
Under the squared observation map $x_t=z_t^2+\eta_t$, both latent signs give the same observation likelihood. We learn the prior and variational posterior jointly and fix the Gaussian observation model to $p(x_t\mid z_t)=\mathcal N(x_t;z_t^2,0.01^2)$. With small opposite offsets at initialization, the two mixture component means follow opposite signs, while the unimodal means are predominantly negative in the examples shown (Figure~\ref{fig:squared}).

\begin{figure}[!htb]\centering
\begin{subfigure}[t]{.48\linewidth}
\paperimage[width=\linewidth,trim=14bp 15bp 0bp 0bp,clip]{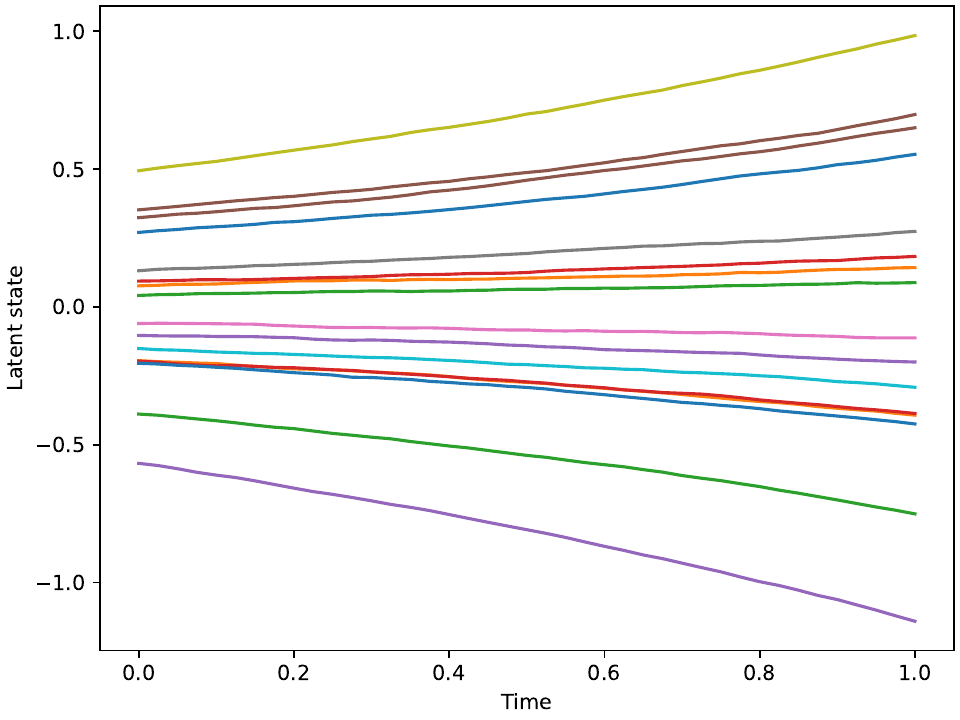}
\caption{Two-component mixture posterior ($K=2$)}
\end{subfigure}\hfill
\begin{subfigure}[t]{.48\linewidth}
\paperimage[width=\linewidth,trim=14bp 15bp 0bp 0bp,clip]{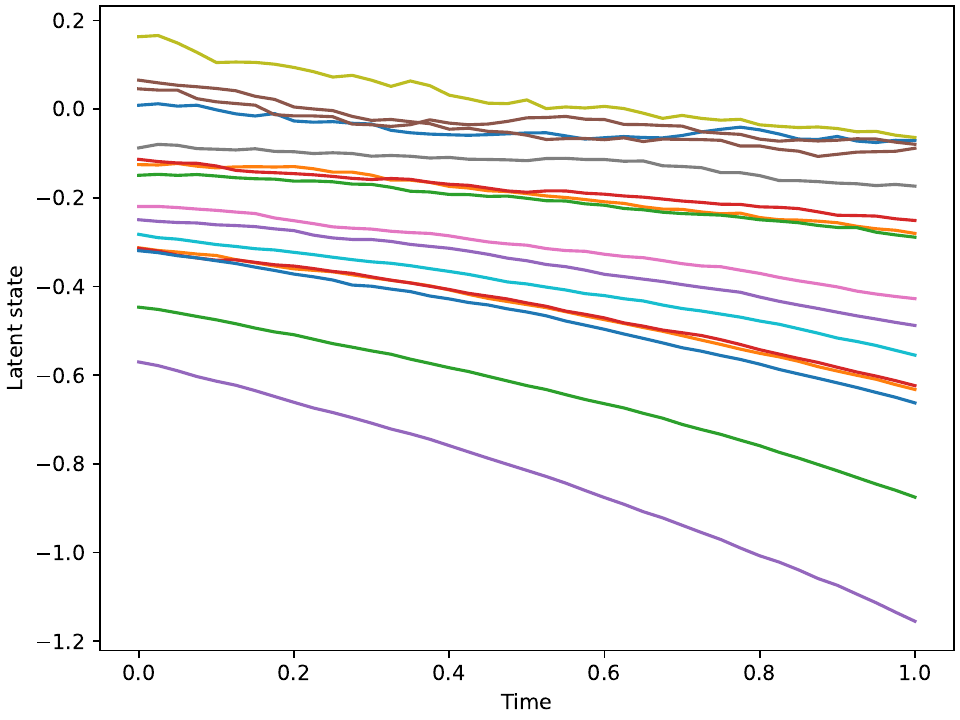}
\caption{Unimodal Gaussian posterior ($K=1$)}
\end{subfigure}
\caption{Latent states plotted against time for trajectories sampled from the learned priors of the models in Figure~\ref{fig:squared}. Panel labels identify the posterior used during training.}\label{fig:squaredprior}
\end{figure}

Figure~\ref{fig:squaredprior} compares latent trajectories sampled from the priors learned with the two posterior families.
\FloatBarrier

\begin{figure}[!htb]\centering
\paperimage[width=.60\linewidth,viewport=32 29 583 425,clip]{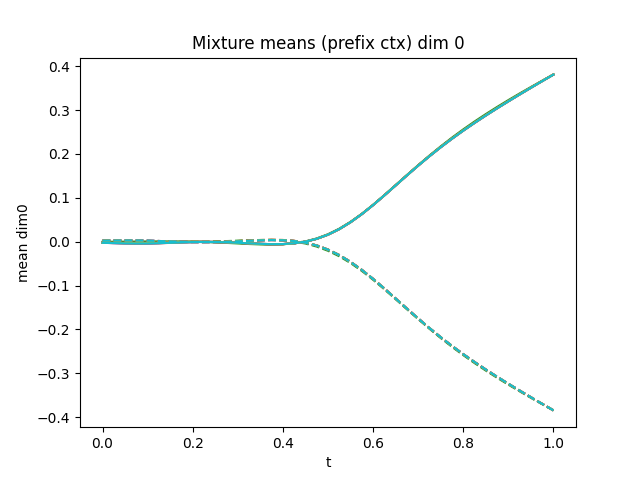}
\caption{Posterior component means against time with a frozen branching prior, conditioned only on observations before $\tau=0.5$. The two mean curves begin to separate around the branching time.}\label{fig:branch}
\end{figure}

\paragraph{Unobserved branching.}
To test whether the posterior can represent two possible futures from a shared prefix, we use a process that follows Ornstein--Uhlenbeck dynamics until $\tau=0.5$, after which a sign sampled independently of the observed prefix determines a persistent drift offset. Since the observations end before branching, they do not identify the future sign. We first learn a Markov SDE prior from complete trajectories, freeze it, and fit a two-component posterior using prefix observations only. The posterior component means begin to separate around the branching time despite the absence of later reconstruction targets (Figure~\ref{fig:branch}). The dynamics term constrains the posterior against this frozen prior over the full interval, including after the last observation.
\FloatBarrier

\subsection{Correlated uncertainty and transition timing}
We compare Gaussian mixtures with Gaussian posteriors using diagonal or full covariance on two subsets of M\"uller--Brown trajectories selected by their endpoints. Both subsets use the fixed prior $dZ_t=-\nabla V(Z_t)\,dt/15+0.7\,dW_t$ in physical space and sparse, noisy observations of the state. The baseline with full covariance tests whether a mixture improves the test objective when a single Gaussian can already capture correlations. Table~\ref{tab:mbsummary} reports the test objectives. Appendix~\ref{app:mb} describes the landscape and trajectory selection and gives the loss decompositions and the A/MB mixture sweep.
\begin{table}[!htbp]\centering\small
\begin{tabular}{lccc}\toprule
Setting & Diagonal Gaussian & Gaussian (full covariance) & Mixture\\\midrule
C/MA, 3 seeds & $50.13\pm0.51$ & $14.87\pm1.88$ & $\mathbf{13.66}\pm0.94$ ($K=16$)\\
A/MB, 7 seeds & $14.06\pm3.12$ & $13.75\pm1.96$ & $\mathbf{8.25}\pm2.71$ ($K=8$)\\\bottomrule
\end{tabular}
\caption{M\"uller--Brown test negative variational bounds (mean $\pm$ standard deviation across seeds; lower is better). Bold marks the lowest mean within each row. The mixture column reports the evaluated $K=16$ model for C/MA and the lowest mean in the A/MB mixture sweep.}\label{tab:mbsummary}
\end{table}

For trajectories ending in C/MA and observed at $t\in\{0,0.1,1\}$, allowing full covariance closes most of the gap between a diagonal Gaussian and the mixture. The mean $\pm$ one SD ranges for the full-covariance Gaussian and the mixture overlap. The dynamics term accounts for most of the difference between the two Gaussian baselines, falling from $45.24$ to $9.96$. Reconstruction stays near $3.2$. The mixture has a mean reconstruction term of $1.68$ and a mean dynamics term of $10.16$. This comparison suggests that covariance flexibility accounts for much of the difference in the reported bounds.

\begin{figure}[!htb]\centering
\newcommand{\mbMeanPanels}[1]{%
  \paperimage[width=.247\linewidth,viewport=30 35 500 331,clip]{#1}\hfill
  \paperimage[width=.247\linewidth,viewport=526 35 996 331,clip]{#1}\hfill
  \paperimage[width=.247\linewidth,viewport=1023 35 1493 331,clip]{#1}\hfill
  \paperimage[width=.247\linewidth,viewport=1519 35 1989 331,clip]{#1}%
}
\begin{subfigure}{\linewidth}\mbMeanPanels{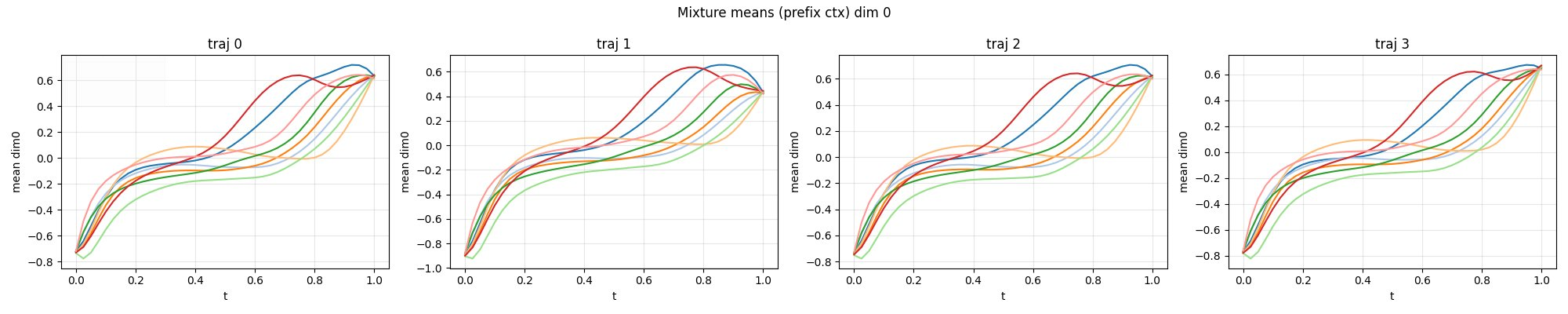}\caption{First coordinate}\end{subfigure}\par\medskip
\begin{subfigure}{\linewidth}\mbMeanPanels{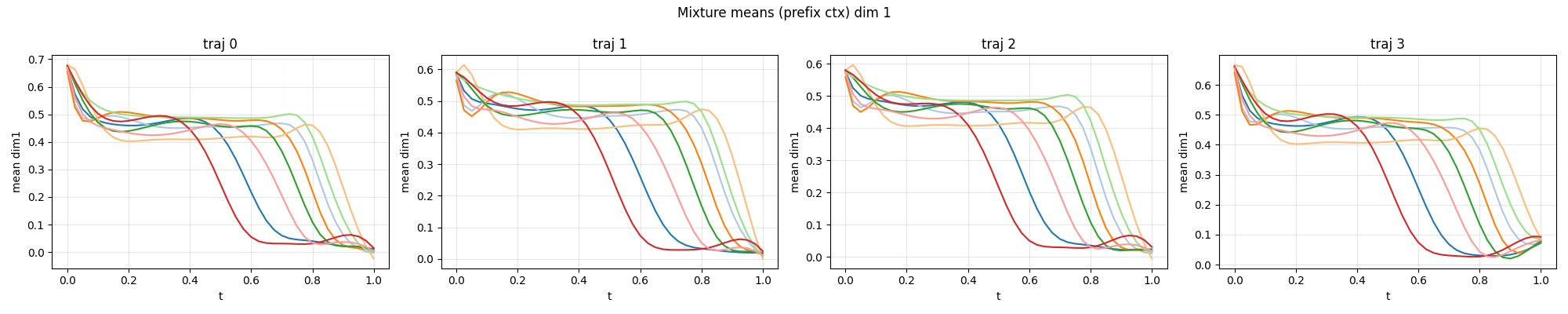}\caption{Second coordinate}\end{subfigure}
\caption{M\"uller--Brown A/MB subset. Each column shows posterior component means against time for one example. The $K=8$ component mean curves change basins at different times.}\label{fig:mb}
\end{figure}

For trajectories ending in A/MB and observed only at $t\in\{0,1\}$, the transition time remains uncertain. All five tested mixture sizes achieved lower mean test bounds than both Gaussian baselines (Table~\ref{tab:mb-amb-test}). The lowest mean was $8.25$ for $K=8$, compared with $13.75$ for the full-covariance Gaussian. The mean $\pm$ one SD ranges for $K=8$ and the full-covariance Gaussian do not overlap. Relative to full covariance, the mixture has lower mean dynamics ($8.37$ versus $13.19$) and reconstruction terms ($-2.02$ versus $-0.97$), and a higher mean initial term ($1.91$ versus $1.53$). In Figure~\ref{fig:mb}, the component means start near one another, then shift toward basin A/MB at different times, with the first coordinate rising and the second falling before the curves converge near the final observation.
\FloatBarrier

\subsection{Stochastic Lorenz and Porto taxi trajectories}
To examine how the choice of posterior affects the test bounds when the prior is learned jointly, we fit four-dimensional latent models from three-dimensional stochastic Lorenz observations and two-dimensional Porto GPS trajectories \citep{taxi2013}. Lorenz uses eight randomly selected observations or all 41 observations per trajectory. Taxi uses 20 subsampled observations, always including the first point, or all 30. Taxi observations lie in $[1,2]$, following an unobserved interval $[0,1]$ that lets the prior evolve from a Gaussian initial distribution before the first GPS observation. We estimate the test objective with 50 posterior marginal samples per trajectory. In sparse settings, we also average over 20 observation subsets. Table~\ref{tab:heldout} reports mean and sample standard deviation over six Lorenz seeds and three taxi seeds. Appendices~\ref{app:lorenz} and~\ref{app:taxi} report the test loss decompositions.

\begin{table}[!htbp]\centering\small
\begin{tabular}{llrrrr}\toprule
Dataset & regime & $K=1$ & $K=2$ & $K=4$ & $K=8$\\\midrule
Lorenz & sparse (8) & $154.00\pm13.76$ & $153.84\pm19.25$ & $150.68\pm12.79$ & $\mathbf{143.69}\pm6.26$\\
Lorenz & dense (41) & $42.29\pm3.81$ & $41.09\pm5.89$ & $\mathbf{39.63}\pm3.97$ & $42.97\pm14.45$\\
Taxi & sparse (20) & $20.83\pm1.17$ & $19.94\pm0.54$ & $19.96\pm0.13$ & $\mathbf{19.30}\pm0.12$\\
Taxi & dense (30) & $19.10\pm0.73$ & $18.33\pm0.11$ & $17.92\pm0.69$ & $\mathbf{17.45}\pm0.32$\\\bottomrule
\end{tabular}
\caption{Test negative variational bounds (mean $\pm$ standard deviation across seeds). The $K=1$ column gives the nELBO, and the $K>1$ columns include the upper bound on the initial KL. Bold marks the lowest mean within each row. Lorenz: 6 seeds; taxi: 3 seeds.}\label{tab:heldout}
\end{table}

In sparse Lorenz, all three tested mixture sizes gave lower mean test bounds than $K=1$. The lowest mean was $143.69$ for $K=8$, compared with $154.00$ for $K=1$. The mean reconstruction and dynamics terms are lower by $6.20$ and $4.57$, respectively, outweighing a $0.45$ higher initial term. In dense Lorenz, $K=2$ and $K=4$ gave lower mean test bounds than $K=1$, and $K=8$ gave a higher mean. The lowest mean was for $K=4$, driven by a $2.70$ lower mean dynamics term with nearly unchanged reconstruction. In both Lorenz regimes, the mean $\pm$ one SD ranges for the mixture with the lowest mean and the $K=1$ baseline overlap.

In the first two sparse Lorenz examples in Figure~\ref{fig:lorenz-pca}, the component means remain close along most of the projected trajectories and spread apart near the bend on the left. This local separation illustrates how a mixture can represent a wider range of posterior marginal shapes over time.

For taxi, all three tested mixture sizes gave lower mean test bounds than $K=1$ in both regimes, with $K=8$ giving the lowest mean in each. In both regimes, the mean $\pm$ one SD ranges for $K=8$ and $K=1$ do not overlap. In the plotted taxi examples, posterior component means stay close or separate locally (Figure~\ref{fig:taxi-pca}).

\paragraph{Generated observation marginals.}
At each evaluation time, we compare real observations from the test set with observations sampled from the learned prior in the shared normalized observation space. We use the biased squared maximum mean discrepancy (MMD) \citep{gretton2012kernel}. We estimate bandwidths from real training observations alone and share them across $K$ for each seed and setting. Table~\ref{tab:paper-mmd-main} uses the same six Lorenz seeds as the objective comparisons and all three taxi seeds. Each checkpoint score averages five generation repeats and the same five evaluation times, including the initial observed time. The reported SD is across training seeds. Appendix~\ref{app:paper-mmd} describes trajectory generation and bandwidth selection.

\begin{table}[!htbp]
\centering\small
\setlength{\tabcolsep}{4pt}
\resizebox{\linewidth}{!}{%
\begin{tabular}{lcccc}
\toprule
Training regime & $K=1$ & $K=2$ & $K=4$ & $K=8$ \\
\midrule
\multicolumn{5}{l}{\textit{Lorenz (6 training seeds)}} \\
Dense (41) & $0.010470\pm 0.002409$ & $0.010381\pm 0.002798$ & $\mathbf{0.009959}\pm 0.002415$ & $0.011222\pm 0.002421$ \\
Sparse (8) & $0.072682\pm 0.014040$ & $0.076460\pm 0.010514$ & $\mathbf{0.071131}\pm 0.012741$ & $0.075132\pm 0.010887$ \\
\midrule
\multicolumn{5}{l}{\textit{Taxi (3 training seeds)}} \\
Dense (30) & $0.001741\pm 0.000630$ & $0.001371\pm 0.000328$ & $\mathbf{0.001186}\pm 0.000173$ & $0.001821\pm 0.000577$ \\
Sparse (20, with start) & $\mathbf{0.001131}\pm 0.000225$ & $0.001317\pm 0.000138$ & $0.001570\pm 0.000338$ & $0.001171\pm 0.000074$ \\
\bottomrule
\end{tabular}%
}
\caption{Time-marginal biased $\mathrm{MMD}^2$ between held-out real and generated observations, with training-reference bandwidths. Entries are mean $\pm$ sample SD across training seeds after averaging five generation repeats and five evaluation times, including the initial observed time. Lorenz uses six seeds and taxi uses three. Lower is better. Bold marks the lowest mean within each row.}
\label{tab:paper-mmd-main}
\end{table}

At the reported bandwidth, $K=4$ has the lowest mean MMD score for both Lorenz settings and dense taxi, while $K=1$ has the lowest mean for sparse taxi. The mean $\pm$ one SD ranges for $K=4$ and $K=1$ overlap in all four settings. The rankings differ from those for the test bounds. These results give limited evidence for a consistent improvement in generated observation marginals. The metric compares distributions at individual times and leaves temporal dependence unmeasured.

%% file: sections/conclusions.tex
\section{Conclusions}\label{sec:conclusions}

We extended SDE Matching to Gaussian mixture posterior marginals while retaining
simulation-free training. In the controlled experiments, the component means
represented both latent signs under a many to one observation map and separated
along different futures after an unobserved branch. Mixtures gave lower mean
test objectives on M\"uller--Brown with only endpoint observations and in
several Lorenz and Porto taxi settings, with less consistent gains in time
marginal $\mathrm{MMD}^2$. Future work could test whether these gains persist
with more expressive posterior observation encoders and higher dimensional
data \citep{marchenko2026sdecast}, investigate mixtures of normalizing flows within the same drift
construction \citep{winther2026introductionstochasticdifferentialequations}, and assess temporal dependence in generated trajectories.

%% file: sections/derivations.tex
\section{Posterior drift construction}\label{app:construction}
For a smooth map $F_\varphi(\epsilon,t,X)$ invertible in $\epsilon$, define
\[
 v(z,t;X)=\partial_tF_\varphi(\epsilon,t,X)
 \big|_{\epsilon=F_\varphi^{-1}(z,t,X)}.
\]
The time derivative holds the base noise and $X$ fixed. The induced density satisfies the continuity equation $\partial_tq_t=-\nabla\cdot(q_tv)$. For an SDE with drift $f$ and diffusion covariance $a=g_\theta g_\theta^\top$, the multidimensional Fokker--Planck equation is
\[
 \partial_t q_t
 =-\nabla\cdot(fq_t)
 +\tfrac12\sum_{i,j}\partial_i\partial_j(a_{ij}q_t),
\]
where $\partial_i=\partial/\partial z_i$. For a matrix field $A$, define $(\nabla\cdot A)_i=\sum_j\partial_j A_{ij}$. The equation then becomes
\[
 \partial_t q_t
 =-\nabla\cdot(fq_t)+\tfrac12\nabla\cdot\bigl(\nabla\cdot(aq_t)\bigr).
\]
The product rule gives
\[
 \nabla\cdot(aq_t)=a\nabla q_t+q_t\nabla\cdot a.
\]
Using $q_t\nabla\log q_t=\nabla q_t$, the proposed drift
\[
 f=v+\tfrac12a\nabla\log q_t+\tfrac12\nabla\cdot a
\]
therefore satisfies
\[
 fq_t=vq_t+\tfrac12\nabla\cdot(aq_t).
\]
Substituting into the Fokker--Planck equation yields
\begin{align*}
 \partial_t q_t
 &=-\nabla\cdot(vq_t)-\tfrac12\nabla\cdot\bigl(\nabla\cdot(aq_t)\bigr)\\
 &\quad+\tfrac12\nabla\cdot\bigl(\nabla\cdot(aq_t)\bigr)\\
 &=-\nabla\cdot(vq_t).
\end{align*}
This recovers the continuity equation for the transport velocity $v$. Under appropriate conditions, the constructed SDE initialized from $q_0$ therefore has the prescribed marginals $q_t$.

The divergence term $\nabla\cdot a$ vanishes when the diffusion is state independent. For the affine map $\mu_k+S_k\epsilon$, this gives equations~\eqref{eq:componentquantities}--\eqref{eq:postdrift}. In particular, at a sampled point the full matrix Gaussian score is $-S_k^{-\top}\epsilon$, not generally $-S_k^{-1}\epsilon$.

A curve with fixed base noise $t\mapsto F_\varphi(\epsilon,t,X)$ is a transport construction, not a realization of the posterior diffusion. Likewise, knowing all marginals at individual times does not determine temporal correlations.

\section{Variational bounds and distinctions between path laws}\label{app:bounds}
We condition on a fixed observation sequence $X=x$ and omit it from the notation. Let $\pi_k$ be nonnegative, sum to one, and be constant in time. The experiments use $\pi_k=1/K$. Define
\[
 q_t=\sum_k\pi_kq_{k,t},\qquad
 \gamma_k(z,t)=\frac{\pi_kq_{k,t}(z)}{q_t(z)},\qquad
 \bar f=\sum_k\gamma_kf_k .
\]
Each component has drift $f_k$ and shares the diffusion covariance
$a=g_\theta g_\theta^\top$. Its Fokker--Planck equation is
\[
 \partial_t q_{k,t}
 =-\nabla\cdot(q_{k,t}f_k)
 +\frac12\sum_{i,j}\partial_i\partial_j(a_{ij}q_{k,t}),
\]
where $\partial_i=\partial/\partial z_i$. The weights $\pi_k$ are constant
in time and space. Differentiating $q_t=\sum_k\pi_kq_{k,t}$ and
substituting the component equations gives
\begin{align*}
 \partial_t q_t
 &=\sum_k\pi_k\partial_t q_{k,t}\\
 &=-\sum_k\pi_k\nabla\cdot(q_{k,t}f_k)
   +\frac12\sum_{i,j}\sum_k\pi_k\partial_i\partial_j(a_{ij}q_{k,t})\\
 &=-\nabla\cdot\left(\sum_k\pi_k q_{k,t}f_k\right)
   +\frac12\sum_{i,j}\partial_i\partial_j
        \left(a_{ij}\sum_k\pi_k q_{k,t}\right).
\end{align*}
In the last line, the spatial derivatives pass through the sum over
components, and the shared $a_{ij}$ factors out of that sum.
For the drift term, $\pi_k q_{k,t}(z)=q_t(z)\gamma_k(z,t)$, so
\[
 \sum_k\pi_k q_{k,t}f_k
 =q_t\sum_k\gamma_k f_k
 =q_t\bar f.
\]
Substituting these two identities yields
\[
 \partial_t q_t=-\nabla\cdot(q_t\bar f)
 +\frac12\sum_{i,j}\partial_i\partial_j(a_{ij}q_t).
\]
This is the forward equation for the SDE with drift $\bar f$ and diffusion
$g_\theta$. With initial density $q_0$, its path law $\bar Q$ has marginals $q_t$.
If the weights vary with time, differentiating $q_t$ adds the term
$\sum_k\dot\pi_k(t)q_{k,t}$.

\subsection{Approximation to the initial KL}\label{app:initial-kl}
The average component KL admits the exact decomposition
\begin{align}
 \sum_k\pi_k\KL(q_{k,0}\|p_0)
 &=\KL(q_0\|p_0)+\sum_k\pi_k\KL(q_{k,0}\|q_0)\\
 &=\KL(q_0\|p_0)+I_q(C;Z_0).\nonumber
\end{align}
The difference between the surrogate and $\mathcal L(\bar Q)$ is $I_q(C;Z_0)$, with $0\leq I_q(C;Z_0)\leq H(\pi)\leq\log K$. This gap is zero when all initial component densities coincide, even if they separate later. It is not a generic penalty for multimodality at every time.

The exact initial mixture KL is also estimable without posterior simulation: sample $c\sim\pi$, $z_0\sim q_{c,0}$, and evaluate $\log q_0(z_0)-\log p_0(z_0)$. Both estimates are compatible with simulation-free training. In our experiments, we use the average component initial KL as a tractable surrogate.

%% file: sections/experimental-details.tex
\section{Experimental protocols and implementation}\label{app:protocols}
\paragraph{Optimization and architecture.} We implement all models in PyTorch and train them with Adam at a fixed learning rate of $10^{-3}$. The posterior encoder is a unidirectional GRU over observations and their timestamps. For experiments with a learned prior, the prior drift is an MLP with SiLU activations. The prior and posterior share a diagonal diffusion. M\"uller--Brown instead uses the fixed analytical prior described below. Taxi training uses gradient clipping at norm one. We draw marginal samples during training. For the generative evaluation, we simulate prior trajectories with an SDE solver after training.
\paragraph{Posterior parameterization.} The GRU processes the $N$ observation--time pairs $(x_{t_i},t_i)$ in temporal order and produces a hidden state $h_i\in\mathbb R^H$ after each pair. At query time $t$, the readout adds the final hidden state $h_N$ to a time-weighted average of all $N$ hidden states:
\begin{equation}\label{eq:contextreadout}
 \alpha_i(t)=\frac{\exp[-(N(t_i-t))^2]}{\sum_{j=1}^N\exp[-(N(t_j-t))^2]},
 \qquad \widetilde h(t)=h_N+\sum_{i=1}^N\alpha_i(t)h_i.
\end{equation}
An MLP with two hidden layers of width $H$ and SiLU activations maps $[\widetilde h(t),t]$ to $2KD$ outputs for the component means and log standard deviations. For the diagonal models, exponentiation gives $\sigma_k(t,X)>0$ and $S_k=\operatorname{diag}(\sigma_k)$. The full covariance baseline instead uses a lower triangular Cholesky factor $S_1$, with positive diagonal entries parameterized by log standard deviations and freely learned entries below the diagonal.
\paragraph{Diffusion and observation model.} Table~\ref{tab:learned-fixed} summarizes which parameters are learned. Where learned, each diagonal entry of the shared diffusion is produced by a scalar MLP with one hidden layer, a Softplus activation, and a sigmoid output. The network takes $z_i$ for squared observations and Lorenz, and $(z_i,t)$ for taxi.

\begin{table}[tbp]
\centering
\resizebox{\textwidth}{!}{%
\begin{tabular}{lccccccc}
\hline
\textbf{Experiment}
  & \textbf{Latent} $D$
  & \textbf{Data dim}
  & \textbf{Hidden} $H$
  & \textbf{Batch}
  & \textbf{LR}
  & \textbf{Iters}
  & \textbf{Prior time-dep.} \\
\hline
Branching, stage 1 ($K=1$, unimodal)
  & 1 & 1 & 100 & 1024 & $10^{-3}$ & 100{,}000 & Yes \\
Branching, stage 2 ($K=2$, frozen prior)
  & 1 & 1 & 100 & 1024 & $10^{-3}$ & 50{,}000  & Yes \\
Squared observation ($K=2$, end to end)
  & 1 & 1 & 100 & 1024 & $10^{-3}$ & 50{,}000  & No \\
MB Basin C/MA ($K=1$ diag, $K=1$ full cov, mixture)
  & 2 & 2 & 100 & 1024 & $10^{-3}$ & 20{,}000  & No \\
MB Basin A ($K=1$ diag, $K=1$ full cov, mixture)
  & 2 & 2 & 100 & 1024 & $10^{-3}$ & 20{,}000  & No \\
Lorenz sparse (8 obs, $K \in \{1,2,4,8\}$)
  & 4 & 3 & 100 & 1024 & $10^{-3}$ & 10{,}000  & No \\
Lorenz dense (41 obs, $K \in \{1,2,4,8\}$)
  & 4 & 3 & 100 & 1024 & $10^{-3}$ & 10{,}000  & No \\
Taxi sparse (20 obs, $K \in \{1,2,4,8\}$)
  & 4 & 2 & 256 & 2048 & $10^{-3}$ & 100{,}000 & Yes \\
Taxi dense (30 obs, $K \in \{1,2,4,8\}$)
  & 4 & 2 & 256 & 2048 & $10^{-3}$ & 100{,}000 & Yes \\
\hline
\end{tabular}%
}
\caption{Hyperparameters for all experiments. In experiments with a learned prior, the prior SDE drift uses 3 hidden
layers of width $H$ with SiLU activations for squared observations and Lorenz,
and 5 layers for taxi. The GRU encoder has hidden size $H$. "Prior time dep."
indicates whether the prior drift takes time $t$ as input. For the taxi experiments the volatility network also takes time $t$ as input.
MB Basin C/MA uses observation times $\{0.0, 0.1, 1.0\}$. MB Basin A uses
$\{0.0, 1.0\}$. Both use a fixed analytical prior with $\sigma = 0.7$.
The Lorenz data simulator uses multiplicative noise with scale $\sigma = 0.15$.}
\label{tab:hyperparams}
\end{table}

\begin{table}[!htb]
\centering
\begin{tabular}{lll}
\toprule
Experiment & Shared SDE diffusion $g$ & Likelihood mean \\
\midrule
Branching, stage 1 & Learned & Fixed, $z_t$ \\
Branching, stage 2 & Frozen after stage 1 & Fixed, $z_t$ \\
Squared observations & Learned & Fixed, $z_t^2$ \\
M\"uller--Brown (both subsets) & Fixed, $0.7I_2$ & Fixed, $z_t$ \\
Stochastic Lorenz (both regimes) & Learned & Learned, $Wz_t+b$ \\
Porto taxi (both regimes) & Learned & Learned, $Wz_t+b$ \\
\bottomrule
\end{tabular}
\caption{Learned and fixed model components. The prior and posterior use the same SDE diffusion. The Gaussian observation covariance is fixed at $0.01^2 I$ throughout, matching the noise added to the simulated observations. For Porto taxi, it specifies the model's observation noise in normalized coordinates.}
\label{tab:learned-fixed}
\end{table}
\FloatBarrier

\section{Controlled synthetic experiments}\label{app:synthetic}
\subsection{Branching dynamics}
\paragraph{Setup.} Until $\tau=0.5$, a one-dimensional Ornstein--Uhlenbeck process follows $dz_t=-a z_tdt+g dW_t$; afterward the drift becomes $-a z_t+b\beta$ for $b\in\{-1,+1\}$ sampled uniformly. We set $a=1$, $\beta=1$, $\sigma_0=0.001$, $g=\sigma_0\sqrt{2a}$, and $z_0\sim\mathcal N(0,\sigma_0^2)$. We use observation noise standard deviation $0.01$ and 40 uniformly spaced observation times on $[0,1]$. In the first stage, we train a $K=1$ model on complete trajectories to learn the prior. In the second stage, we freeze that prior and condition a $K=2$ posterior on prefix observations alone.

\subsection{Sign-ambiguous observations}
\paragraph{Setup.} The latent SDE generating the data is $dz_t=0.7 z_tdt+0.01dW_t$ with $z_0\sim\mathcal N(0,0.25^2)$; observations follow $x_t=z_t^2+\eta_t$, $\eta_t\sim\mathcal N(0,0.01^2)$. We initialize the two posterior component means with small opposite offsets to break symmetry and learn the model prior and variational posterior jointly. The observation likelihood remains fixed to $\mathcal N(x_t;z_t^2,0.01^2)$; the analytical SDE above specifies the data generator, not a frozen model prior.

\section{M\"uller--Brown energy landscape}\label{app:mb}
The prior evolves on $[0,1]$ according to
\[
dZ_t=-\tfrac{1}{15}\nabla V(Z_t)\,dt+0.7\,dW_t,\qquad
Z_0\sim\mathcal N\bigl((-0.82,0.62),0.05^2I_2\bigr).
\]
The observation noise standard deviation is $0.01$. The C/MA subset is observed at $t\in\{0,0.1,1\}$, and the A/MB subset at $t\in\{0,1\}$. We report means and standard deviations across three seeds for C/MA and seven for A/MB.
\paragraph{Potential and geometry.} For coordinates $(x,y)$, the potential is
\[
 V(x,y)=\sum_{j=1}^4 A_j\exp\!\left[a_j(x-x_j^0)^2+b_j(x-x_j^0)(y-y_j^0)+c_j(y-y_j^0)^2\right],
\]
with coefficients
\[
\begin{aligned}
A&=(-200,-100,-170,15), & a&=(-1,-1,-6.5,0.7),\\
b&=(0,0,11,0.6), & c&=(-10,-10,-6.5,0.7),\\
x^0&=(1,0,-0.5,-1), & y^0&=(0,0.5,1.5,1).
\end{aligned}
\] The basin labels A/MB, B/MC, and C/MA denote minima near $(0.62,0.03)$, $(-0.05,0.47)$, and $(-0.56,1.44)$, respectively. Trajectories start near the saddle $(-0.82,0.62)$, are simulated with Euler--Maruyama on $[0,1]$, and are selected by their terminal basin. Observations have likelihood $p(x_t\mid z_t)=\mathcal N(x_t;z_t,0.01^2I_2)$. Thus uncertainty arises between observation times rather than from projecting to fewer observed dimensions.

\begin{figure}[!htb]\centering
\begin{subfigure}[t]{0.28\linewidth}\centering\paperimage[width=\linewidth]{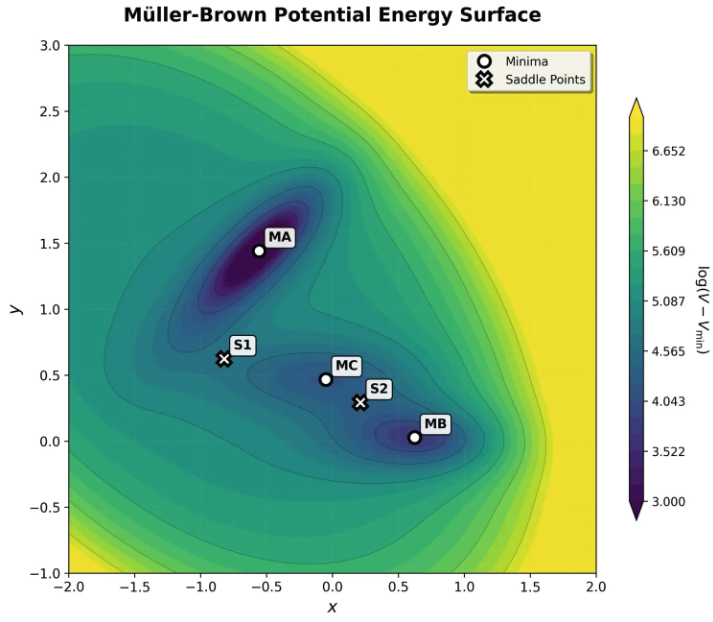}\caption{Energy landscape}\end{subfigure}
\hfill
\begin{subfigure}[t]{0.70\linewidth}\centering\paperimage[width=\linewidth]{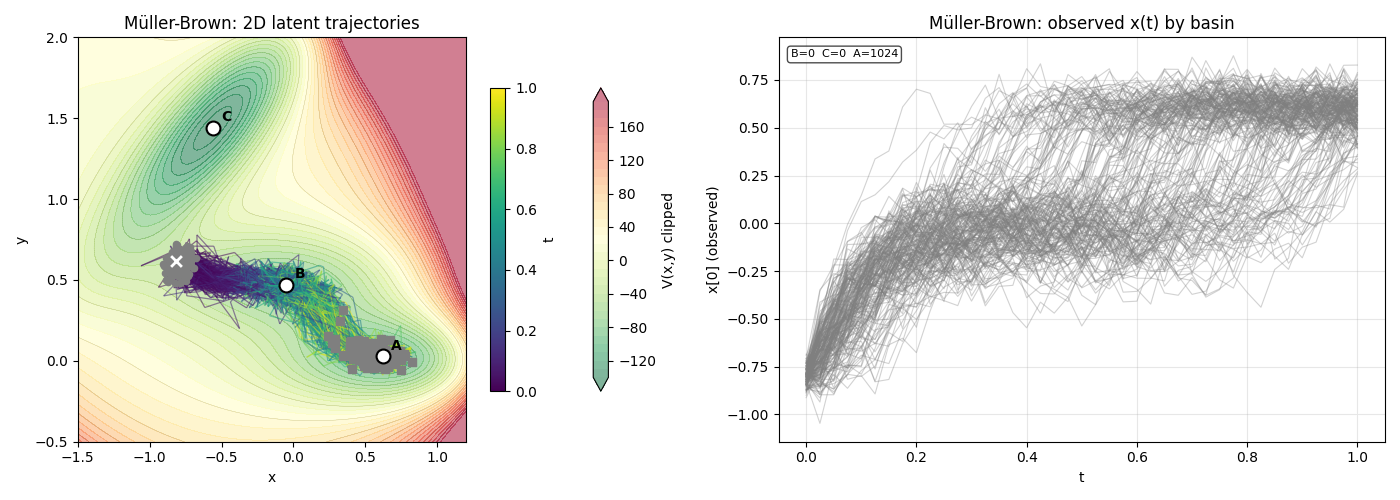}\caption{Transition timing}\end{subfigure}
\par\medskip
\caption{M\"uller--Brown landscape and variable transition time on paths reaching basin A/MB.}\label{app:mbdata}
\end{figure}
\FloatBarrier

\paragraph{Reading the test loss tables.} In the M\"uller--Brown, Lorenz, and taxi tables, the total test bound is the sum of the reconstruction, dynamics, and initial terms. For mixtures, the initial column reports the average component KL in Equation~\eqref{eq:mixtureobjective}.

\begin{table}[!hb]
\centering\small
\setlength{\tabcolsep}{4pt}
\begin{tabular}{lrrrr}
\toprule
Posterior & Total bound & Reconstruction & Dynamics & Initial KL \\
\midrule
Diagonal Gaussian & $50.13 \pm 0.51$ & $3.16 \pm 0.46$ & $45.24 \pm 0.37$ & $1.73 \pm 0.29$ \\
Full-covariance Gaussian & $14.87 \pm 1.88$ & $3.20 \pm 0.64$ & $\mathbf{9.96} \pm 1.50$ & $\mathbf{1.72} \pm 0.19$ \\
Mixture ($K=16$) & $\mathbf{13.66} \pm 0.94$ & $\mathbf{1.68} \pm 0.36$ & $10.16 \pm 0.94$ & $1.82 \pm 0.08$ \\
\bottomrule
\end{tabular}
\caption{M\"uller--Brown C/MA test loss decomposition (mean $\pm$ SD across three training seeds). Bold marks the lowest mean in each column.}
\label{tab:mb-cma-test}
\end{table}

\begin{table}[!htb]
\centering\small
\setlength{\tabcolsep}{4pt}
\begin{tabular}{lrrrr}
\toprule
Posterior & Total bound & Reconstruction & Dynamics & Initial KL \\
\midrule
Full-covariance Gaussian & $13.747 \pm 1.955$ & $-0.967 \pm 0.874$ & $13.188 \pm 1.818$ & $\mathbf{1.526} \pm 0.215$ \\
Diagonal Gaussian & $14.058 \pm 3.115$ & $0.130 \pm 2.002$ & $12.402 \pm 2.734$ & $\mathbf{1.526} \pm 0.179$ \\
Mixture ($K=2$) & $10.590 \pm 1.272$ & $-0.425 \pm 1.101$ & $9.321 \pm 1.497$ & $1.694 \pm 0.186$ \\
Mixture ($K=4$) & $9.644 \pm 3.931$ & $-1.240 \pm 0.802$ & $9.070 \pm 3.398$ & $1.814 \pm 0.098$ \\
Mixture ($K=8$) & $\mathbf{8.254} \pm 2.712$ & $\mathbf{-2.024} \pm 0.420$ & $8.373 \pm 2.422$ & $1.905 \pm 0.086$ \\
Mixture ($K=16$) & $9.198 \pm 2.235$ & $-0.982 \pm 0.969$ & $8.163 \pm 1.931$ & $2.018 \pm 0.088$ \\
Mixture ($K=32$) & $8.309 \pm 2.255$ & $-1.120 \pm 1.141$ & $\mathbf{7.374} \pm 2.292$ & $2.056 \pm 0.060$ \\
\bottomrule
\end{tabular}
\caption{M\"uller--Brown A/MB test loss decomposition (mean $\pm$ SD across seven training seeds). Bold marks the lowest mean in each column.}
\label{tab:mb-amb-test}
\end{table}

\FloatBarrier

\newcommand{\appendixPCAPanels}[1]{%
  \paperimage[width=.247\linewidth,viewport=30 35 500 331,clip]{#1}\hfill
  \paperimage[width=.247\linewidth,viewport=526 35 996 331,clip]{#1}\hfill
  \paperimage[width=.247\linewidth,viewport=1023 35 1493 331,clip]{#1}\hfill
  \paperimage[width=.247\linewidth,viewport=1519 35 1989 331,clip]{#1}%
}

\section{Stochastic Lorenz system}\label{app:lorenz}
The data simulator has state $y_t\in\mathbb R^3$ and follows
\[
 dy_t=\begin{pmatrix}10(y_{2,t}-y_{1,t})\\28y_{1,t}-y_{2,t}-y_{1,t}y_{3,t}\\y_{1,t}y_{2,t}-\frac83y_{3,t}\end{pmatrix}dt
 +0.15\operatorname{diag}(|y_{1,t}|,|y_{2,t}|,|y_{3,t}|)\,dW_t,
 \qquad y_0\sim\mathcal N(0,I_3).
\]
We simulate with Euler--Maruyama, normalize the observed coordinates over the dataset, and add Gaussian observation noise with standard deviation $0.01$. The learned model instead has latent state $z_t\in\mathbb R^4$ and observation likelihood $p_\theta(x_t\mid z_t)=\mathcal N(x_t;Wz_t+b,0.01^2I_3)$, with $W\in\mathbb R^{3\times4}$ and $b\in\mathbb R^3$ learned jointly with the prior and posterior. Sparse runs condition on eight randomly selected observations. Dense runs use all 41.

\begin{figure}[!htb]
\centering
\appendixPCAPanels{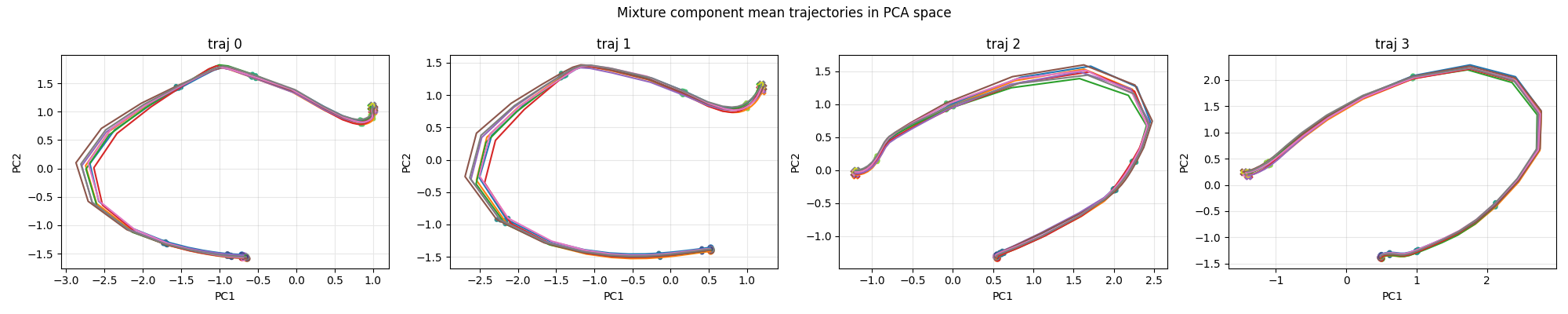}
\caption{Stochastic Lorenz with sparse observations and $K=8$. Each panel shows posterior component means for one test example projected onto the first two latent principal components, with PC1 on the horizontal axis and PC2 on the vertical axis.}\label{fig:lorenz-pca}
\end{figure}

\begin{figure}[!htb]
\centering
\newcommand{\lorenzLabelMask}[4]{%
  \makebox[0pt][r]{%
    \raisebox{\dimexpr\linewidth*#2/700\relax}[0pt][0pt]{%
      {\color{white}\rule{\dimexpr\linewidth*#3/700\relax}{\dimexpr\linewidth*#4/700\relax}}}%
    \hspace{\dimexpr\linewidth*#1/700\relax}}%
}
\newcommand{\lorenzPriorPanel}[2]{%
  \paperimage[width=\linewidth]{#1}%
  \makebox[0pt][r]{%
    \raisebox{\dimexpr\linewidth*68/700\relax}[0pt][0pt]{%
      \paperimage[width=\dimexpr\linewidth*71/700\relax]{#2}}%
    \hspace{\dimexpr\linewidth*112/700\relax}}%
  \lorenzLabelMask{214}{530}{254}{22}%
  \lorenzLabelMask{418}{82}{31}{17}%
  \lorenzLabelMask{154}{121}{29}{18}%
  \lorenzLabelMask{64}{328}{31}{18}%
}
\begin{subfigure}[t]{.48\linewidth}
\lorenzPriorPanel{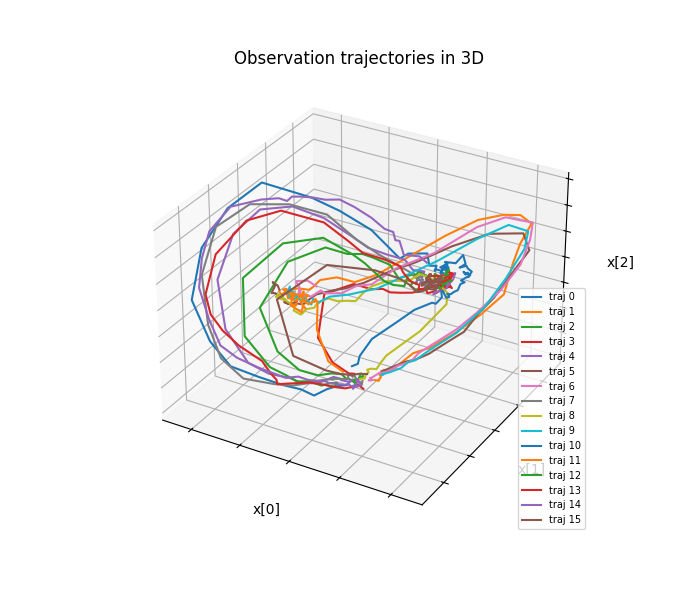}{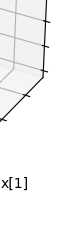}
\caption{Unimodal Gaussian posterior ($K=1$)}
\end{subfigure}\hfill
\begin{subfigure}[t]{.48\linewidth}
\lorenzPriorPanel{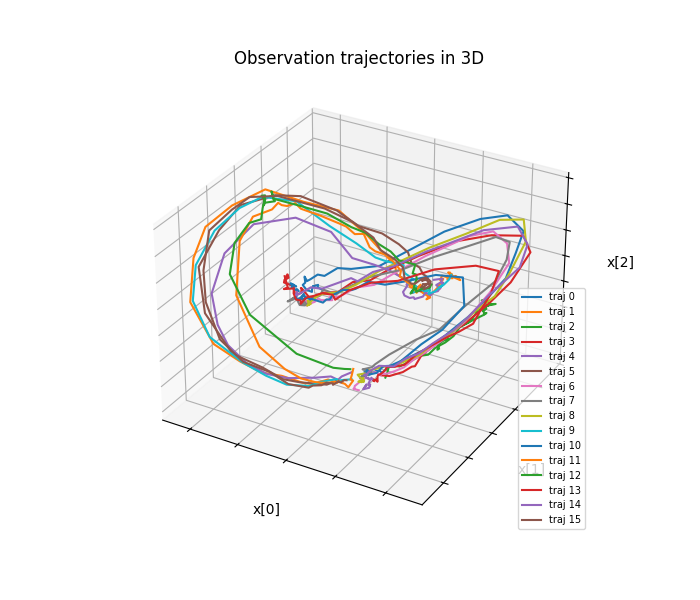}{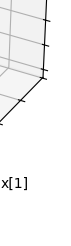}
\caption{Mixture posterior ($K=8$)}
\end{subfigure}
\caption{Stochastic Lorenz trajectories generated from the learned priors in observation space. Both models were trained with eight observations per trajectory using training seed 57. Panel labels identify the posterior used during training.}\label{fig:lorenz-prior-samples}
\end{figure}

\begin{table}[!htb]
\centering\small
\setlength{\tabcolsep}{4pt}
\begin{tabular}{lrrrr}
\toprule
Posterior & Total bound & Reconstruction & Dynamics & Initial KL \\
\midrule
Diagonal Gaussian & $154.005 \pm 13.757$ & $89.707 \pm 11.344$ & $58.539 \pm 2.777$ & $\mathbf{5.759} \pm 0.264$ \\
Mixture ($K=2$) & $153.843 \pm 19.247$ & $91.063 \pm 15.062$ & $56.867 \pm 4.282$ & $5.913 \pm 0.329$ \\
Mixture ($K=4$) & $150.684 \pm 12.789$ & $88.313 \pm 10.181$ & $56.409 \pm 3.207$ & $5.962 \pm 0.399$ \\
Mixture ($K=8$) & $\mathbf{143.685} \pm 6.260$ & $\mathbf{83.503} \pm 5.030$ & $\mathbf{53.972} \pm 2.381$ & $6.211 \pm 0.242$ \\
\bottomrule
\end{tabular}
\caption{Sparse Lorenz (8 observations) test loss decomposition (mean $\pm$ SD across six training seeds). Bold marks the lowest mean in each column.}
\label{tab:lorenz-sparse-test}
\end{table}

\begin{table}[!htb]
\centering\small
\setlength{\tabcolsep}{4pt}
\begin{tabular}{lrrrr}
\toprule
Posterior & Total bound & Reconstruction & Dynamics & Initial KL \\
\midrule
Diagonal Gaussian & $42.287 \pm 3.810$ & $12.779 \pm 2.364$ & $27.352 \pm 1.338$ & $\mathbf{2.156} \pm 0.212$ \\
Mixture ($K=2$) & $41.090 \pm 5.887$ & $\mathbf{12.441} \pm 2.632$ & $26.451 \pm 2.946$ & $2.198 \pm 0.392$ \\
Mixture ($K=4$) & $\mathbf{39.633} \pm 3.966$ & $12.799 \pm 2.213$ & $\mathbf{24.648} \pm 1.830$ & $2.186 \pm 0.242$ \\
Mixture ($K=8$) & $42.973 \pm 14.448$ & $14.319 \pm 7.222$ & $26.319 \pm 6.728$ & $2.335 \pm 0.516$ \\
\bottomrule
\end{tabular}
\caption{Dense Lorenz (41 observations) test loss decomposition (mean $\pm$ SD across six training seeds). Bold marks the lowest mean in each column.}
\label{tab:lorenz-dense-test}
\end{table}

\FloatBarrier

\section{Porto taxi trajectories}\label{app:taxi}
\paragraph{Data and preprocessing.} GPS observations contain longitude and latitude. We retain trajectories within the Porto city bounding box with 30 to 45 points, truncate each to its first 30 points, and use a 90/10 training/test split. We normalize each coordinate using its training set mean and standard deviation.
\paragraph{Observation window and model.} The latent prior starts from $z_0\sim\mathcal N(0,I_4)$ at $t=0$, while the 30 GPS observations lie in $[1,2]$. The unobserved interval $[0,1]$ lets the learned prior transform its Gaussian initial distribution before the first observation. The model has four latent dimensions and likelihood $p_\theta(x_t\mid z_t)=\mathcal N(x_t;Wz_t+b,0.01^2I_2)$ with learned $W\in\mathbb R^{2\times4}$ and $b\in\mathbb R^2$. Both the prior drift and diffusion depend on time.

\begin{figure}[!htb]
\centering
\appendixPCAPanels{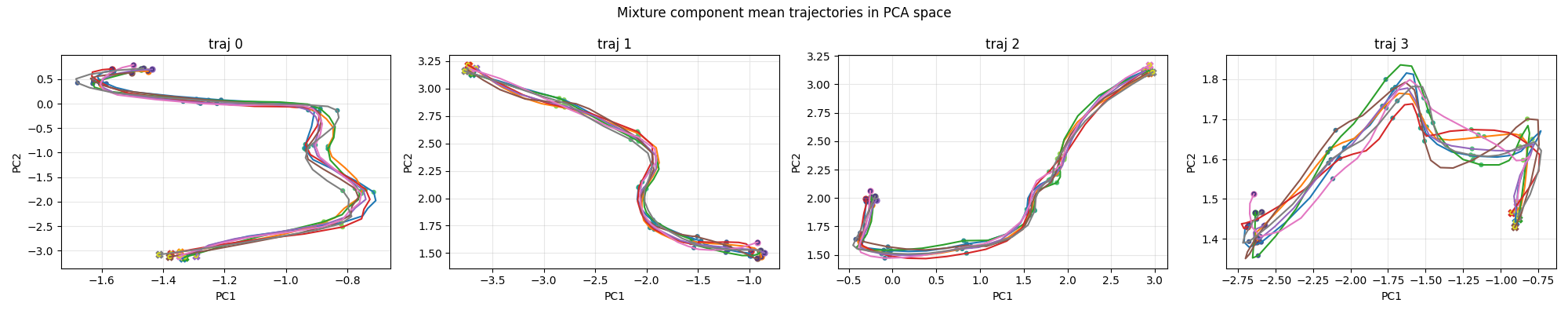}
\caption{Porto taxi with sparse observations and $K=8$. Each panel shows posterior component means for one test example projected onto the first two latent principal components, with PC1 on the horizontal axis and PC2 on the vertical axis.}\label{fig:taxi-pca}
\end{figure}

\begin{figure}[!htb]
\centering
\begin{subfigure}[t]{.48\linewidth}
\paperimage[width=\linewidth]{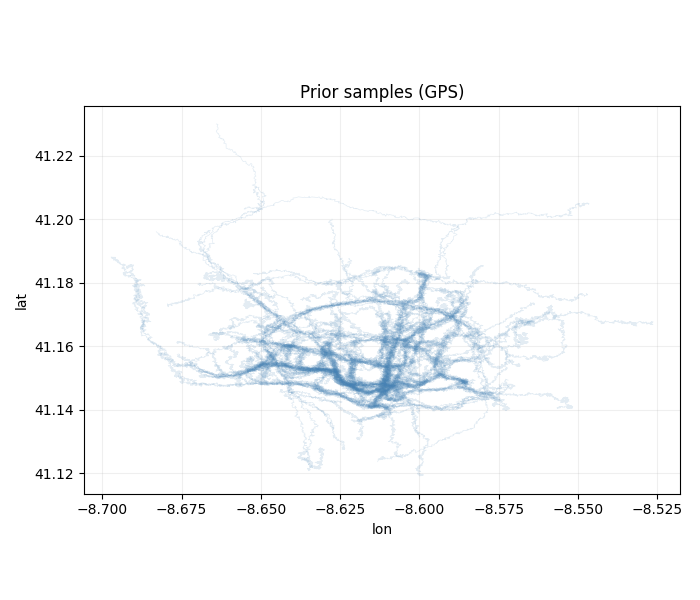}
\caption{Unimodal Gaussian posterior ($K=1$)}
\end{subfigure}\hfill
\begin{subfigure}[t]{.48\linewidth}
\paperimage[width=\linewidth]{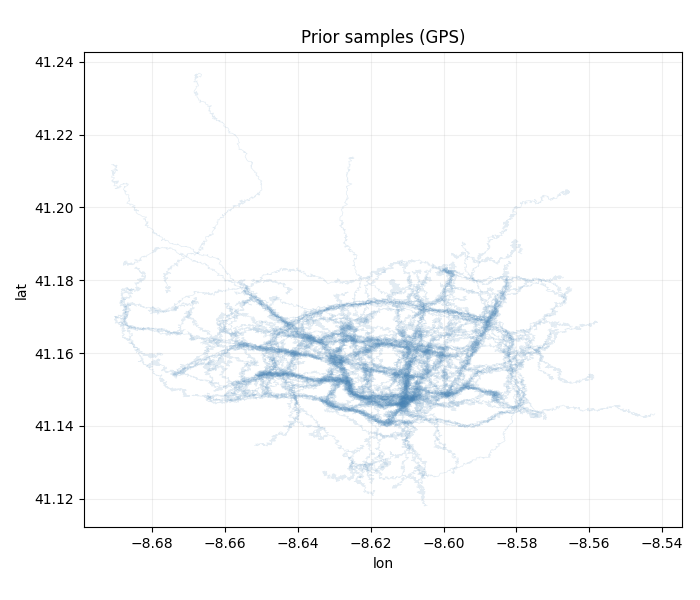}
\caption{Mixture posterior ($K=8$)}
\end{subfigure}
\caption{Porto taxi trajectories generated from the learned priors, shown in GPS coordinates. Both models were trained with 20 observations per trajectory, including the first point. Panel labels identify the posterior used during training.}\label{fig:taxi-prior-samples}
\end{figure}

\begin{table}[!htb]
\centering\small
\setlength{\tabcolsep}{4pt}
\begin{tabular}{lrrrr}
\toprule
Posterior & Total bound & Reconstruction & Dynamics & Initial KL \\
\midrule
Diagonal Gaussian & $20.827 \pm 1.170$ & $3.099 \pm 1.069$ & $17.672 \pm 0.210$ & $0.056 \pm 0.001$ \\
Mixture ($K=2$) & $19.941 \pm 0.540$ & $2.892 \pm 0.431$ & $\mathbf{16.994} \pm 0.125$ & $0.055 \pm 0.013$ \\
Mixture ($K=4$) & $19.961 \pm 0.134$ & $2.726 \pm 0.339$ & $17.184 \pm 0.408$ & $0.051 \pm 0.004$ \\
Mixture ($K=8$) & $\mathbf{19.303} \pm 0.125$ & $\mathbf{2.232} \pm 0.023$ & $17.030 \pm 0.150$ & $\mathbf{0.042} \pm 0.004$ \\
\bottomrule
\end{tabular}
\caption{Sparse Porto taxi (20 observations) test loss decomposition (mean $\pm$ SD across three training seeds). Bold marks the lowest mean in each column.}
\label{tab:taxi-sparse-test}
\end{table}

\begin{table}[!htb]
\centering\small
\setlength{\tabcolsep}{4pt}
\begin{tabular}{lrrrr}
\toprule
Posterior & Total bound & Reconstruction & Dynamics & Initial KL \\
\midrule
Diagonal Gaussian & $19.102 \pm 0.729$ & $1.046 \pm 0.140$ & $18.025 \pm 0.663$ & $0.030 \pm 0.011$ \\
Mixture ($K=2$) & $18.329 \pm 0.109$ & $0.856 \pm 0.116$ & $17.443 \pm 0.202$ & $0.031 \pm 0.003$ \\
Mixture ($K=4$) & $17.922 \pm 0.691$ & $0.560 \pm 0.402$ & $17.341 \pm 0.284$ & $\mathbf{0.022} \pm 0.005$ \\
Mixture ($K=8$) & $\mathbf{17.453} \pm 0.321$ & $\mathbf{0.262} \pm 0.158$ & $\mathbf{17.168} \pm 0.151$ & $0.023 \pm 0.012$ \\
\bottomrule
\end{tabular}
\caption{Dense Porto taxi (30 observations) test loss decomposition (mean $\pm$ SD across three training seeds). Bold marks the lowest mean in each column.}
\label{tab:taxi-dense-test}
\end{table}

\FloatBarrier

\section{Generative marginal evaluation}\label{app:paper-mmd}
For each checkpoint, we generate 2,048 trajectories per repeat and sample
observation noise. We obtain the five repeat seeds by adding $100,\ldots,104$ to
the training seed. We evaluate at the observation times nearest to the
fractions $\{0,0.25,0.5,0.75,1\}$ of the observed interval. Euler--Maruyama
uses 5,800 steps over that interval for both datasets, with an additional
5,800 steps for the unobserved taxi interval $[0,1]$.

At each time we compare up to 1,024 held-out real observations with 1,024
generated observations in the shared normalized observation space.
We use a Gaussian kernel with bandwidth $\ell_t$, the median positive
pairwise Euclidean distance among up to 512 real training observations at
that time. The training reference and held-out subsets are fixed across
models and repeats for each setting and training seed. The biased
$\mathrm{MMD}^2$ estimator includes diagonal kernel terms. We average across
evaluation times and repeats before summarizing across training seeds.